\documentclass[letterpaper,journal]{IEEEtran}
\usepackage{amsmath,amsfonts,amssymb,amsthm}
\usepackage{algorithm}
\usepackage{algpseudocode}
\usepackage{array}
\usepackage[caption=false,font=footnotesize,labelfont=rm,textfont=rm]{subfig}
\usepackage{textcomp}
\usepackage{stfloats}
\usepackage{cancel}
\usepackage{url}
\usepackage{multirow}
\usepackage{makecell}
\usepackage{verbatim}
\usepackage{diagbox}
\usepackage{booktabs}
\usepackage{graphicx}
\usepackage{cite}
\usepackage{hyperref}
\hypersetup{hidelinks}
\usepackage{mathrsfs}
\usepackage{bbm}
\usepackage{newtxtext}
\usepackage[table]{xcolor}
\definecolor{CARBlue}{RGB}{221,232,248}
\providecommand{\safeincludegraphics}[2][]{%
\IfFileExists{#2}{\includegraphics[#1]{#2}}{%
\fbox{\parbox[c][1.22in][c]{0.94\linewidth}{\centering
Figure placeholder: \texttt{\detokenize{#2}}}}}}

\begin{document}

\title{CAR-KV: Conditional Visual KV Selection and\\
Incremental Delivery for Disaggregated\\
Edge VLM Serving}
\author{Han Shen, Fanyang Meng,~\IEEEmembership{Member,~IEEE}, Zhongqiang Zhang, Ye Wang, and Yongsheng Liang
    \thanks{This work was partially supported by the Major Key Project of Peng Cheng Laboratory under Grant PCL2025A03, the National Natural Science Foundation of China under Grant No. 62571160, and the Engineering Technology R\&D Center of Guangdong Provincial Universities (2024GCZX004). (\textit{Corresponding author: Fanyang Meng.})}
    \thanks{Han Shen is with the Peng Cheng Laboratory, Shenzhen 518060, China and is also with the School of Information Science and Technology, Harbin Institute of Technology, Shenzhen 518055, China (e-mail: shenh@stu.hit.edu.cn).}
    \thanks{Fanyang Meng, Zhongqiang Zhang and Ye Wang are with the Peng Cheng Laboratory, Shenzhen 518060, China (e-mail: mengfy@pcl.ac.cn; zhangzhq@pcl.ac.cn, wangy02@pcl.ac.cn)}
    \thanks{Yongsheng Liang is with the School of Information Science and Technology, Harbin Institute of Technology, Shenzhen 518055, China, and is also with the GuangDong Engineering Technology Research Center of Edge Intelligence, Shenzhen Technology University, Shenzhen 518118, China (e-mail: liangys@hit.edu.cn)}
}

\maketitle

\begin{abstract}
Prefill--decode (PD) disaggregation in edge
vision-language model (VLM) serving requires transferring
large visual key-value (KV) caches between computing
nodes, resulting in substantial communication overhead
and memory consumption at the decoding node.
Visual KV eviction provides an
effective means of alleviating both constraints by selectively
retaining informative KV entries. However, existing approaches predominantly rely
on static importance rankings, overlooking
the inherent non-additivity of visual KV contributions to attention reconstruction. 
As the retained subset evolves, changes in attention
normalization and reconstruction residuals can alter
the relative contributions of the remaining candidates.
Motivated by this observation, we propose CAR-KV,
a training-free framework for conditional visual KV
selection and incremental delivery.
Within each request, Conditional Attention Reconstruction
(CAR) iteratively selects visual KV entries according to
their marginal reconstruction gains conditioned on the
currently retained subset.
Across queries sharing a visual prefix,
Task-Conditional KV Reuse (TCR) incorporates cache
availability into visual KV selection and transmits
only the missing KV entries.
Experiments on two VLMs and four visual question-answering
benchmarks demonstrate that CAR is particularly effective
under stringent KV budgets. With only 5\% of the original KV cache retained, CAR
improves ANLS by up to 3.3 percentage points over
state-of-the-art methods.
On an RTX 4090--Jetson AGX Orin testbed, CAR-KV reduces
cumulative forward traffic by 34.3\% and median three-query
session latency by up to 18.2\% compared with independent
delivery, while reducing persistent KV storage by 85.2\%
compared with dense prefix reuse.
\end{abstract}



\section{Introduction}
\label{sec:introduction}
Vision-Language Models (VLMs) have demonstrated remarkable capabilities in multimodal understanding and visual reasoning~\cite{llava,bai2025qwen25vl}, enabling a wide range of applications. While conventional VLM serving primarily relies on centralized cloud infrastructure, deploying VLMs at the network edge has attracted increasing attention due to the growing demands for low-latency inference and data privacy~\cite{feng2026e2llm}. In particular, latency-sensitive applications, such as medical image analysis and autonomous navigation, require timely responses and efficient processing of sensitive visual data, making edge-based inference an attractive alternative to cloud-centric deployment.

To improve inference efficiency, recent VLM serving systems adopt prefill--decode (PD) disaggregation, separating compute-intensive prefill from memory-bandwidth-sensitive decoding across dedicated nodes~\cite{huang2026edgesd,dist,split}. In edge deployments, disaggregation is particularly relevant when prefill and decode run on heterogeneous or resource-constrained nodes---for instance, offloading heavy visual prefill to a capable edge node while keeping decoding isolated on a memory-bounded or latency-sensitive node serving concurrent streams. However, transferring large visual KV caches over bandwidth-limited edge links can introduce substantial communication overhead~\cite{cachegen}, especially when high-resolution images or videos produce thousands of visual tokens~\cite{hua2026channel}.

\begin{figure}[!t]
    \centering
    \includegraphics[width=\columnwidth]{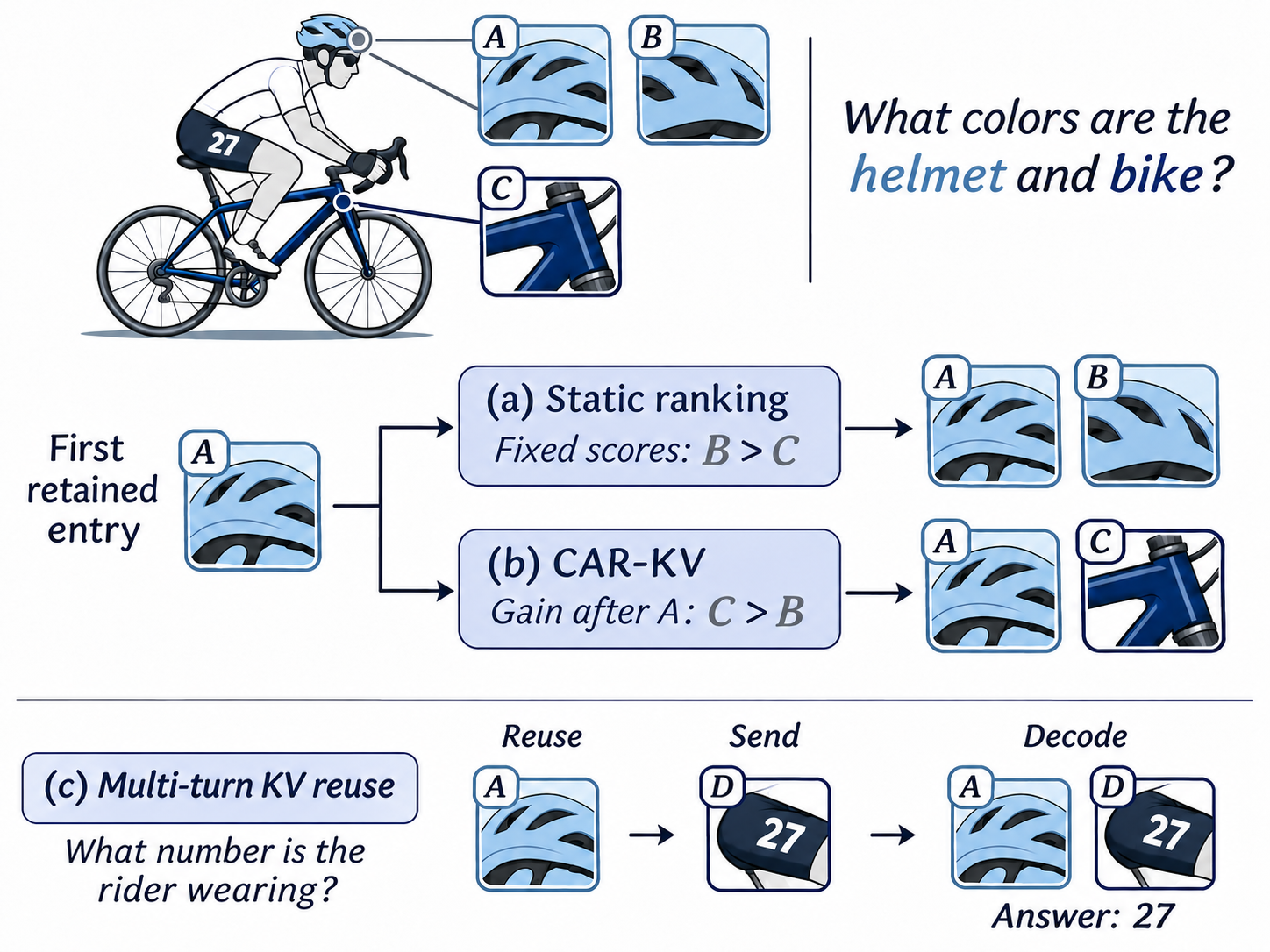}
    \caption{Conditional selection and incremental delivery of visual KV entries.
(a) Static ranking retains two entries that capture the helmet color. (b) After
retaining A, CAR-KV selects C for its larger marginal reconstruction gain,
preserving evidence about the bike color. (c) The decoding node reuses cached
entry A and receives only D.}
    \label{fig:motivation}
\end{figure}

 Since KV-cache size grows linearly with sequence length, these visual tokens significantly increase both memory consumption and the volume of KV data transferred between computing nodes. Such overhead can become a critical bottleneck in resource-constrained edge environments, potentially offsetting the benefits of PD disaggregation. Nevertheless, recent studies have shown that visual representations exhibit substantial redundancy, and that removing a considerable proportion of visual tokens can preserve model performance with only minor degradation~\cite{fastv,visionzip}. This observation suggests that selectively transferring task-relevant visual KV states could provide an effective means of reducing inter-node communication overhead in disaggregated VLM serving.

 Existing approaches commonly rely on attention-based importance scores, token recency, or cross-modal relevance to identify KV entries for retention~\cite{zhang2023h2o,xiao2024efficient,liu2026tgv}. However, an individual importance score does not
necessarily reflect the additional contribution of
a visual KV entry to attention reconstruction, as
its information may overlap with that of other
retained entries. Consequently, as shown in Fig.~\ref{fig:motivation}, the utility of retaining a particular visual KV entry depends not only on its individual importance but also on the visual KV states already selected for retention. 


These observations suggest that efficient visual KV delivery should account for both the conditional utility of individual KV entries and the task-dependent reuse of cached information. Building on these observations, we propose \textbf{CAR-KV, a conditional visual KV selection and delivery framework} for PD-disaggregated VLM serving. The central idea is to minimize redundant KV transmission by jointly exploiting intra-request visual redundancy and inter-request task-dependent reuse. To this end, we develop two complementary components: \textbf{Conditional
Attention Reconstruction (CAR)} and \textbf{Task-Conditional KV Reuse  (TCR)} for Incremental KV cache Delivery. CAR addresses the selection of visual KV states within an individual inference request. Instead of relying on fixed token-importance rankings, CAR evaluates the marginal contribution of each candidate visual KV entry conditioned on the states already selected. Specifically, it measures the reduction in attention-output distortion when a candidate KV entry is added to the retained subset, enabling iterative selection of visually informative KV states under a given transmission budget. In this way, CAR-KV explicitly accounts for the redundancy among visual KV entries and prioritizes those providing additional information beyond the already retained states.

Across successive queries sharing a visual context, the
communication cost of KV delivery depends on both the
task-specific KV selection and the cache state at the
decoding node. TCR incorporates cache availability into
visual KV selection by identifying reusable visual and
nonvisual prefix states and evaluating cached visual KV
entries as substitutes for missing CAR-selected entries.
Such substitutions are guided by the CAR reconstruction
criterion, allowing the selected KV subset to adapt to
the receiver's cache state. The remaining KV entries
are incrementally delivered to construct the task-specific
KV view, thereby reducing inter-node communication
overhead under the same KV budget.

Our main contributions are summarized as follows:
\begin{itemize}
    \item \textbf{Conditional visual KV selection.}
    We formulate visual KV selection as a conditional attention 
    reconstruction problem and develop CAR to evaluate the marginal 
    reconstruction gain of each candidate conditioned on the already 
    retained KV entries. By dynamically updating candidate contributions, 
    CAR preferentially retains complementary visual information under 
    stringent KV budgets.

    \item \textbf{Task-conditional KV reuse and incremental delivery.}
    We develop TCR to exploit reusable visual and nonvisual KV states 
    across successive queries sharing a visual context. TCR further 
    incorporates cache availability into visual KV selection through 
    reconstruction-constrained substitution and incrementally delivers 
    only the remaining missing entries.

    \item \textbf{Experimental and system evaluation.}
    We evaluate CAR across two VLM architectures and four visual 
    question-answering benchmarks and implement CAR-KV on a 
    heterogeneous RTX 4090--Jetson AGX Orin testbed. Experimental 
    results demonstrate improved inference quality under stringent 
    KV budgets and reduced communication overhead and session latency 
    through incremental KV delivery.
\end{itemize}

The remainder of this paper is organized as follows.
Section II reviews the background and related work.
Section III analyzes the limitations of static KV ranking
and presents the proposed CAR method.
Section IV introduces the TCR mechanism for incremental
KV delivery across successive queries.
Section V evaluates the proposed framework through
extensive experiments and system-level measurements.
Finally, Section VI concludes this paper.

\section{Background}
\subsection{Vision-Language Models}
Modern VLMs usually combine a vision encoder, a modality projector, and a Large Language Model (LLM). A Vision Transformer~\cite{vit} turns visual inputs into a large number of visual tokens, and the projector maps them into the text embedding space. After that, the projected visual features are concatenated with text embeddings to form a multimodal sequence, which goes through causal self-attention in each transformer layer~\cite{attention}. During inference, VLMs follow the autoregressive decoding of LLMs and cache the key-value states of earlier tokens to speed up generation. Because the KV cache scales linearly with sequence length, a single video can easily take tens of thousands of tokens when a dynamic-resolution vision encoder is used, leading to heavy KV cache memory overhead.
\subsection{Efficient Inference for VLMs}
\subsubsection{PD Disaggregation}
LLM inference can be divided into the prefill and decode stages. The prefill stage processes the entire input sequence to compute contextual representations and generate KV cache. The decode stage then autoregressively generates tokens conditioned on previously generated outputs. PD disaggregation is a technique that explicitly decouples these two stages during inference, enabling deployment strategies tailored to the unique resource requirements of each stage. For instance, DistServe~\cite{dist} pioneeringly maps prefill and decode onto separate GPUs so each can be optimized independently. Similarly, Splitwise~\cite{split} decouples prompt processing from token generation across different machines, while TetriInfer~\cite{tetri} adopts a disaggregated design to mitigate cross-task interference. Building on this paradigm, MemServe~\cite{mem} investigates memory management optimizations for disaggregated serving, and TaiChi~\cite{tai} combines disaggregated and aggregated execution through specialized GPU roles and adaptive scheduling to maximize goodput under varying Service Level Objectives (SLOs). More recently, Adrenaline~\cite{adr} improves serving efficiency by offloading part of the decode-stage attention computation back to prefill instances.
\subsubsection{Token pruning and KV eviction}
Existing methods for reducing memory overhead in VLM inference generally fall into two categories: token pruning and KV cache eviction. Token pruning drops redundant tokens before or during the prefill stage in a one-shot manner. For example, FastV~\cite{fastv} and VisionZip~\cite{visionzip} discard tokens based on attention scores, whereas CDPruner~\cite{cd} uses text embeddings to guide the pruning process. However, such one-shot removal is inflexible and often leads to noticeable information loss. In contrast, KV cache eviction trims cached states after prefill to lower memory footprint during decoding. H2O~\cite{zhang2023h2o} and SnapKV~\cite{snap} rank KV entries using attention scores, while PyramidKV~\cite{pyramid}, SparseMM~\cite{sparse}, and Ada-KV~\cite{ada} dynamically distribute cache budgets across layers or attention heads. Yet most of these approaches overlook the modality gap and treat visual and textual tokens uniformly, resulting in suboptimal retention. Although AirCache~\cite{air} selects key text tokens to evaluate visual importance, it introduces extra computational overhead and does not analyze cross-modal information flow when allocating budgets. TGV-KV~\cite{liu2026tgv} exploits text-to-vision attention
to allocate layer-wise KV budgets and estimate the
importance of visual KV entries.
CriticalKV~\cite{pmlr-v306-feng26j} evaluates KV importance
from an output perturbation perspective by jointly
considering attention weights, value states, and
output projection matrices.

Despite their different importance criteria, both
methods rely on static rankings during KV selection.
However, the contribution of a visual KV entry
depends on the information already captured by
the retained entries, and its relative importance
may change as the selection progresses.

\section{Conditional Visual KV Eviction}
In this section, we first revisit the fundamentals of KV caching and existing visual KV eviction methods. We then present our key observation regarding the conditional utility of visual KV entries. Finally, we introduce the design of our proposed CAR-KV framework.
\subsubsection{Prefill Phase}
First, the vision encoder and text tokenizer map visual inputs and text prompts to visual tokens $\mathbf{X}_v \in \mathbb{R}^{N_v \times d}$ and text tokens $\mathbf{X}_t \in \mathbb{R}^{N_t \times d}$, with $N_v$ and $N_t$ as their respective token counts and $d$ as the hidden dimension. Both sets of tokens are joined into a single sequence $\mathbf{X} \in \mathbb{R}^{(N_v+N_t)\times d}$. At each layer, self-attention computes

\begin{equation}
\mathbf{Q} = \mathbf{X}\mathbf{W}_Q,\quad
\mathbf{K} = \mathbf{X}\mathbf{W}_K,\quad
\mathbf{V} = \mathbf{X}\mathbf{W}_V,
\label{eq:prefill_qkv}
\end{equation}
where $\mathbf{W}_Q$, $\mathbf{W}_K$, and $\mathbf{W}_V \in \mathbb{R}^{d\times d}$ are pretrained projection weights. Attention weights are then obtained via
\begin{equation}
\mathbf{A} =
\operatorname{softmax}\left(
\frac{\mathbf{Q}\mathbf{K}^{T}}{\sqrt{d_k}}
+\mathbf{M}
\right),
\end{equation}
where $d_k$ is the per-head key dimension, and $\mathbf{M}$ denotes the causal mask with $-\infty$ on the strict upper triangle and $0$ elsewhere.

\subsubsection{Decode Phase}
In step $t$ of token-by-token generation, the model takes a single token $\mathbf{x}\in\mathbb{R}^{d}$ as input and appends its key and value states to the cache:

\begin{equation}
\mathbf{K} =
\operatorname{concat}
(\mathbf{K},\mathbf{x}\mathbf{W}_K)
\in \mathbb{R}^{(N_v+N_t+t)\times d},
\label{eq:decode_key}
\end{equation}

\begin{equation}
\mathbf{V} =
\operatorname{concat}
(\mathbf{V},\mathbf{x}\mathbf{W}_V)
\in \mathbb{R}^{(N_v+N_t+t)\times d}.
\label{eq:decode_value}
\end{equation}

Because $\mathbf{K}$ and $\mathbf{V}$ expand linearly with $t$, long multimodal sequences can put heavy memory strain on decoding nodes with tight memory budgets.

\subsubsection{Text-Grounded KV Eviction}
Existing visual KV eviction methods aim to reduce
KV cache consumption by selectively retaining
important visual KV entries after the prefill phase.
Among them, TGV-KV leverages
text-vision attention to guide layer-wise
budget allocation and visual KV selection.
Specifically, the retention budget of each
layer is determined by the normalized
text-vision attention:

\begin{equation}
\beta_l =
\frac{
\sum_{i,j}[\mathbf{A}_l^{(TV)}]_{ij}
}{
\sum_{l'=1}^{L}
\sum_{i,j}[\mathbf{A}_{l'}^{(TV)}]_{ij}
},
\label{eq:tgv_budget}
\end{equation}
where $\mathbf{A}_l^{(TV)}
\in \mathbb{R}^{N_t\times N_v}$
denotes the text-vision attention matrix
in layer $l$, and $L$ is the number of
transformer layers. The importance of
each visual KV entry is further estimated
by aggregating the attention received
from text tokens:

\begin{equation}
s_{l,j}^{(V)}
=
\sum_{i=1}^{N_t}
\tilde{w}_{l,i}
[\mathbf{A}_l^{(TV)}]_{ij},
\label{eq:tgv_importance}
\end{equation}
where $\tilde{w}_{l,i}$ represents
the normalized importance weight of
text token $i$, derived from text-text
attention. Visual KV entries are then
selected according to their importance
scores under the allocated budget,
while text KV entries are prioritized
for retention.

\subsection{Key Insight: Limitation of Static Importance Ranking and Conditional Utility of Visual KV Entries}
\subsubsection{\textbf{Image-Level Redundancy}} 
\begin{figure}
    \centering
    \includegraphics[width=\linewidth]{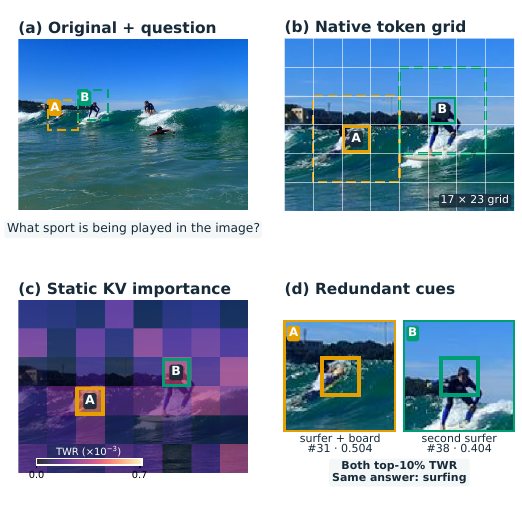}
    \caption{Illustration of task-dependent visual redundancy. (a) Original image and textual question. (b) Native visual-token partition, with two representative regions highlighted. (c) Spatial distribution of static visual KV importance scores. (d) Two task-relevant regions depicting different surfers. Although both regions receive high importance scores, they provide overlapping semantic evidence for identifying the activity as surfing.}
    \label{fig:placeholder}
\end{figure}

Natural images often contain multiple visual regions that provide overlapping semantic information for the same task. As illustrated in Fig.~\ref{fig:placeholder}, we consider a surfing scene with the question "What sport is being played in the image?" Regions A and B depict two different surfers,
each providing similar semantic evidence relevant
to identifying the activity as surfing. As shown in Fig.~\ref{fig:placeholder}(c), the two regions receive relatively high static importance scores, with representative visual tokens ranked 31st and 38th among 391 tokens, respectively, placing both within the top 10\%. However, despite their individual relevance, these regions convey largely overlapping task-specific information. Once one region has been retained, the other may provide limited additional evidence for answering the question. This observation suggests that the individual importance of a visual token does not necessarily reflect its additional contribution given the visual information already selected for retention.

\subsubsection{\textbf{KV-Level Conditional Contribution}}
The image-level observation above suggests that
individually important visual regions may still
provide overlapping task-relevant information.
We next investigate whether such redundancy also
affects the contribution of visual KV entries
during cache selection.
\begin{figure*}[!t]
    \centering
    \includegraphics[width=\textwidth]{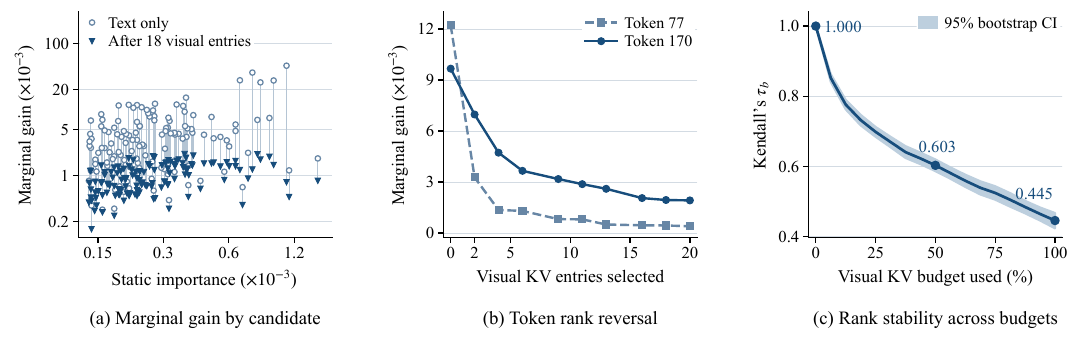}
\caption{The retained set alters candidate utility during selection.
(a) Candidate reconstruction gains drop substantially once other entries are retained.
(b) Candidate rankings can reverse dynamically (e.g., Token~170 overtakes Token~77 after two entries are retained).
(c) Rank correlation with the initial ordering drops steadily as budget usage grows across 32 images. Shaded bands show 95\% bootstrap confidence intervals.}
    \label{fig:kv_conditional}
\end{figure*}
Fig.~\ref{fig:kv_conditional}(a) compares the
static importance of each candidate with its
marginal contribution to attention-output
reconstruction. The static importance scores only partially capture
the ordering of marginal reconstruction gains,
with Spearman coefficients of $0.29$ and $0.49$
before and after retaining 18 visual KV entries,
respectively. More importantly, although the
static importance of each candidate remains
unchanged, its marginal reconstruction gain varies
with the currently retained KV set. This indicates
that a fixed importance score cannot fully
characterize the contribution of a visual KV entry
during the selection process.

This effect can further change the relative
priority between candidates. As illustrated in
Fig.~\ref{fig:kv_conditional}(b), Token 77 initially
provides a larger reconstruction gain than Token
170 ($12.22$ vs. $9.67$). After two other visual KV
entries are selected, however, their ordering is
reversed ($3.28$ vs. $6.98$), while both candidates
remain unselected. The change therefore arises from
the updated retained set rather than from removing
either candidate. We further evaluate this effect
across 32 images and 239 image--layer selection
trajectories. As shown in
Fig.~\ref{fig:kv_conditional}(c), Kendall's
$\tau_b$ between the current and initial gain
rankings decreases from $1$ at the beginning of
selection to $0.603$ at $50\%$ of the target
budget and $0.445$ when the target budget is fully
consumed. These results show that the initial
candidate ranking becomes increasingly stale as
the retained KV set evolves.

Taken together, these results reveal that the
marginal reconstruction contribution of a visual
KV entry is conditioned on the KV states already
retained. This observation motivates dynamically
re-evaluating candidate gains during selection,
rather than relying on a fixed one-shot ranking.

\subsubsection{\textbf{Mathematical Explanation}}
To explain the above observations, we analyze
how retaining an additional KV entry affects
the reconstructed attention output.
Consider a fixed attention head and query.
Let $\mathcal{C}$ denote the fixed set of
retained non-visual KV indices and
$\mathcal{S}$ the currently selected
visual KV indices.

The reconstructed attention output is

\begin{equation}
\widehat{\mathbf{o}}(\mathcal{S})
=
\frac{
\sum_{j\in\mathcal{C}\cup\mathcal{S}}
\alpha_j\mathbf{v}_j
}{
\sum_{j\in\mathcal{C}\cup\mathcal{S}}
\alpha_j
},
\label{eq:insight_reconstruction}
\end{equation}
where $\alpha_j$ and $\mathbf{v}_j$ denote
the full-cache attention weight and value
vector of KV entry $j$, respectively.

When an additional visual KV entry $i$
is selected, the resulting change in the
reconstructed attention output can be
expressed as

\begin{equation}
\begin{aligned}
\boldsymbol{\delta}_i(\mathcal{S})
&=
\widehat{\mathbf{o}}(\mathcal{S}\cup\{i\})
-\widehat{\mathbf{o}}(\mathcal{S})\\
&=
\frac{\alpha_i}{
W(\mathcal{S})+\alpha_i}
\left(
\mathbf{v}_i-
\widehat{\mathbf{o}}(\mathcal{S})
\right),
\end{aligned}
\label{eq:insight_delta}
\end{equation}
where
$W(\mathcal{S})=
\sum_{j\in\mathcal{C}\cup\mathcal{S}}\alpha_j$.

Equation~\eqref{eq:insight_delta} reveals
that the contribution of a visual KV entry
is determined not only by its attention
weight $\alpha_i$, but also by the difference
between its value vector and the current
reconstructed attention output.
Since $\widehat{\mathbf{o}}(\mathcal{S})$
depends on the retained KV set,
the contribution of the same candidate
may change as the selection progresses.

To quantify this effect, let
$\mathbf{o}^{\mathrm{full}}$ denote the
full-cache attention output and define
the reconstruction error as

\begin{equation}
\mathcal{E}(\mathcal{S})
=
\left\|
\mathbf{o}^{\mathrm{full}}-
\widehat{\mathbf{o}}(\mathcal{S})
\right\|_2^2.
\label{eq:insight_error}
\end{equation}

The marginal reconstruction gain of
candidate $i$ is then

\begin{equation}
\Delta(i\mid\mathcal{S})
=
\mathcal{E}(\mathcal{S})
-
\mathcal{E}(\mathcal{S}\cup\{i\}).
\label{eq:insight_gain}
\end{equation}

Let
$\mathbf{e}(\mathcal{S})
=\mathbf{o}^{\mathrm{full}}-
\widehat{\mathbf{o}}(\mathcal{S})$.
Substituting \eqref{eq:insight_delta}
into \eqref{eq:insight_gain} yields

\begin{equation}
\begin{aligned}
\Delta(i\mid\mathcal{S})
=&\;
2\mathbf{e}(\mathcal{S})^{\mathrm T}
\boldsymbol{\delta}_i(\mathcal{S})\\
&-
\left\|
\boldsymbol{\delta}_i(\mathcal{S})
\right\|_2^2.
\end{aligned}
\label{eq:insight_exact_gain}
\end{equation}

This expression explicitly demonstrates
that the marginal reconstruction gain
depends on the current retained set
through both the reconstruction residual
and the incremental attention-output change.

\par\noindent\textbf{Key Observation.}
The marginal contribution of a visual KV
entry to attention-output reconstruction
is generally conditioned on the KV entries
already selected for retention.
Consequently, static importance ranking
may fail to identify the most beneficial
visual KV entries as the retained set
evolves. This observation motivates a
conditional selection strategy that
dynamically evaluates the marginal
reconstruction gains of candidate
visual KV entries.

\subsection{Visual KV Eviction via Conditional Attention Reconstruction}
\label{sec:car}

Motivated by the above observation, we propose
Conditional Attention Reconstruction (CAR),
a training-free visual KV eviction method that
selects visual KV entries according to their
contributions to attention-output reconstruction.
Unlike conventional importance-based selection,
CAR-KV explicitly considers the visual KV entries
already selected for retention and dynamically
updates the marginal reconstruction gain of
each candidate.

\noindent\textbf{Attention Reconstruction Objective.}
For each layer $l$, let $\mathcal{V}_l$ denote
the set of visual KV indices, $\mathcal{C}_l$
the fixed set of retained non-visual KV indices,
and $B_l$ the visual KV retention budget.
Our objective is to select a visual KV subset
$\mathcal{S}_l\subseteq\mathcal{V}_l$ with
$|\mathcal{S}_l|=B_l$ that best preserves
the original attention outputs.

Specifically, given an attention head $h$
and a textual query $q$, the full-cache
attention output is expressed as

\begin{equation}
\mathbf{o}_{l,h,q}^{\mathrm{full}}
=
\sum_{j\in\mathcal{I}_l}
\alpha_{l,h,q,j}\mathbf{v}_{l,h,j},
\label{eq:car_full}
\end{equation}
where $\mathcal{I}_l$ denotes the complete
KV index set, $\alpha_{l,h,q,j}$ is the
attention weight assigned to entry $j$,
and $\mathbf{v}_{l,h,j}$ is its value vector.

Given the selected visual KV set
$\mathcal{S}_l$, the retained KV indices
are $\mathcal{R}_l=\mathcal{C}_l\cup\mathcal{S}_l$.
The corresponding attention output is
reconstructed by renormalizing the
attention weights over the retained entries:

\begin{equation}
\widehat{\mathbf{o}}_{l,h,q}(\mathcal{S}_l)
=
\frac{
\sum_{j\in\mathcal{R}_l}
\alpha_{l,h,q,j}\mathbf{v}_{l,h,j}
}{
\sum_{j\in\mathcal{R}_l}
\alpha_{l,h,q,j}
}.
\label{eq:car_reconstruction}
\end{equation}

To evaluate the fidelity of the retained
KV set, we define a weighted attention
reconstruction error over a set of recent
textual queries $\mathcal{Q}_l$:

\begin{equation}
\mathcal{E}_l(\mathcal{S}_l)
=
\sum_{h=1}^{H}
\sum_{q\in\mathcal{Q}_l}
\gamma_{l,h,q}
\left\|
\mathbf{o}_{l,h,q}^{\mathrm{full}}
-
\widehat{\mathbf{o}}_{l,h,q}(\mathcal{S}_l)
\right\|_2^2,
\label{eq:car_error}
\end{equation}
where $H$ denotes the number of query heads.
The weighting coefficient is defined as

\begin{equation}
\gamma_{l,h,q}
=
\frac{\omega_{l,q}}
{H\max\left(
\epsilon,
\frac{1}{|\mathcal{Q}_l|}
\sum_{q'\in\mathcal{Q}_l}
\|\mathbf{o}_{l,h,q'}^{\mathrm{full}}\|_2^2
\right)},
\label{eq:car_weight}
\end{equation}
where $\omega_{l,q}$ represents the normalized
textual query importance derived from
text-text attention, and $\epsilon$ is a
small constant for numerical stability.
This weighting accounts for differences
in query significance and attention-output
magnitudes across heads.

The visual KV selection problem is then
formulated as

\begin{equation}
\begin{aligned}
\min_{\mathcal{S}_l}\quad
&\mathcal{E}_l(\mathcal{S}_l),\\
\mathrm{s.t.}\quad
&\mathcal{S}_l\subseteq\mathcal{V}_l,\\
&|\mathcal{S}_l|=B_l.
\end{aligned}
\label{eq:car_objective}
\end{equation}

\noindent\textbf{Conditional Reconstruction Gain.}
Directly optimizing the above objective
requires searching over a combinatorial
number of visual KV subsets.
To address this challenge, we introduce
a conditional reconstruction gain that
quantifies the reduction in reconstruction
error obtained by adding a candidate
visual KV entry $i$ to the current set
$\mathcal{S}_l$:

\begin{equation}
\Delta_l(i\mid\mathcal{S}_l)
=
\mathcal{E}_l(\mathcal{S}_l)
-
\mathcal{E}_l(\mathcal{S}_l\cup\{i\}).
\label{eq:car_gain}
\end{equation}

As established in the preceding subsection,
this gain depends on the current selection
rather than solely on the individual
attention importance of candidate $i$.
To evaluate it efficiently, we maintain
the accumulated attention weight and
weighted value sum over the retained set.
For simplicity, omitting the layer, head,
and query indices, we define

\begin{equation}
W(\mathcal{S})=
\sum_{j\in\mathcal{C}\cup\mathcal{S}}\alpha_j,
\quad
\mathbf{R}(\mathcal{S})=
\sum_{j\in\mathcal{C}\cup\mathcal{S}}
\alpha_j\mathbf{v}_j.
\label{eq:car_stats}
\end{equation}

The reconstructed output is therefore
$\widehat{\mathbf{o}}(\mathcal{S})=
\mathbf{R}(\mathcal{S})/W(\mathcal{S})$.
When candidate $i$ is added, the change
in attention output can be computed as

\begin{equation}
\boldsymbol{\delta}_i(\mathcal{S})
=
\frac{
\alpha_i
\left(
\mathbf{v}_i-
\widehat{\mathbf{o}}(\mathcal{S})
\right)
}{
W(\mathcal{S})+\alpha_i
}.
\label{eq:car_delta}
\end{equation}

Let
$\mathbf{e}(\mathcal{S})=
\mathbf{o}^{\mathrm{full}}-
\widehat{\mathbf{o}}(\mathcal{S})$
denote the current reconstruction residual.
The conditional reconstruction gain can
then be calculated exactly as

\begin{equation}
\begin{aligned}
\Delta_l(i\mid\mathcal{S}_l)
=
\sum_{h,q}\gamma_{l,h,q}
\Big(
&2\mathbf{e}_{l,h,q}^{\mathrm{T}}
\boldsymbol{\delta}_{l,h,q,i}\\
&-
\|\boldsymbol{\delta}_{l,h,q,i}\|_2^2
\Big).
\end{aligned}
\label{eq:car_exact_gain}
\end{equation}

This formulation allows candidate gains to be
evaluated incrementally using the accumulated
attention statistics, avoiding repeated
reconstruction of the attention output from
scratch.

\noindent\textbf{Conditional Greedy Selection.}
Based on the conditional reconstruction gain,
we develop an iterative greedy selection
strategy. Starting from an empty visual
KV set $\mathcal{S}_l^{(0)}=\varnothing$,
CAR-KV selects the candidate with the
largest marginal reconstruction gain:

\begin{equation}
i_t^*
=
\arg\max_{
i\in\mathcal{P}_l\setminus\mathcal{S}_l^{(t)}
}
\Delta_l(i\mid\mathcal{S}_l^{(t)}),
\label{eq:car_greedy}
\end{equation}
where $\mathcal{P}_l\subseteq\mathcal{V}_l$
is a candidate pool constructed from
text-guided visual attention scores.

The retained set is updated by
$\mathcal{S}_l^{(t+1)}
=\mathcal{S}_l^{(t)}\cup\{i_t^*\}$.
After each selection, the accumulated
attention statistics are updated, and
the reconstruction gains of the remaining
candidates are recalculated to reflect
the newly retained KV information.
The procedure terminates when the
allocated visual KV budget is reached.

To limit computational overhead, we restrict
conditional selection to a subset of layers
with high cross-modal attention mass and
construct a compact candidate pool for each
selected layer. The resulting KV entries
retain their original precision and sequence
order. CAR-KV operates entirely on prefill
attention statistics without additional
model training or decoding probes, making
it suitable for visual KV reduction before
cache transfer in disaggregated VLM serving.

\section{Task-Conditional KV Reuse and Incremental Delivery}
\label{sec:conditional_reuse}

Successive queries about the same image often require
different but overlapping sets of visual KV entries.
In disaggregated PD inference, independently transferring
these sets leads to repeated transmission of shared KV
states. Once a KV entry has been delivered to the decoding
node, it can be retained and reused by subsequent queries.

\begin{figure*}[!t]
    \centering
    \includegraphics[width=\textwidth]{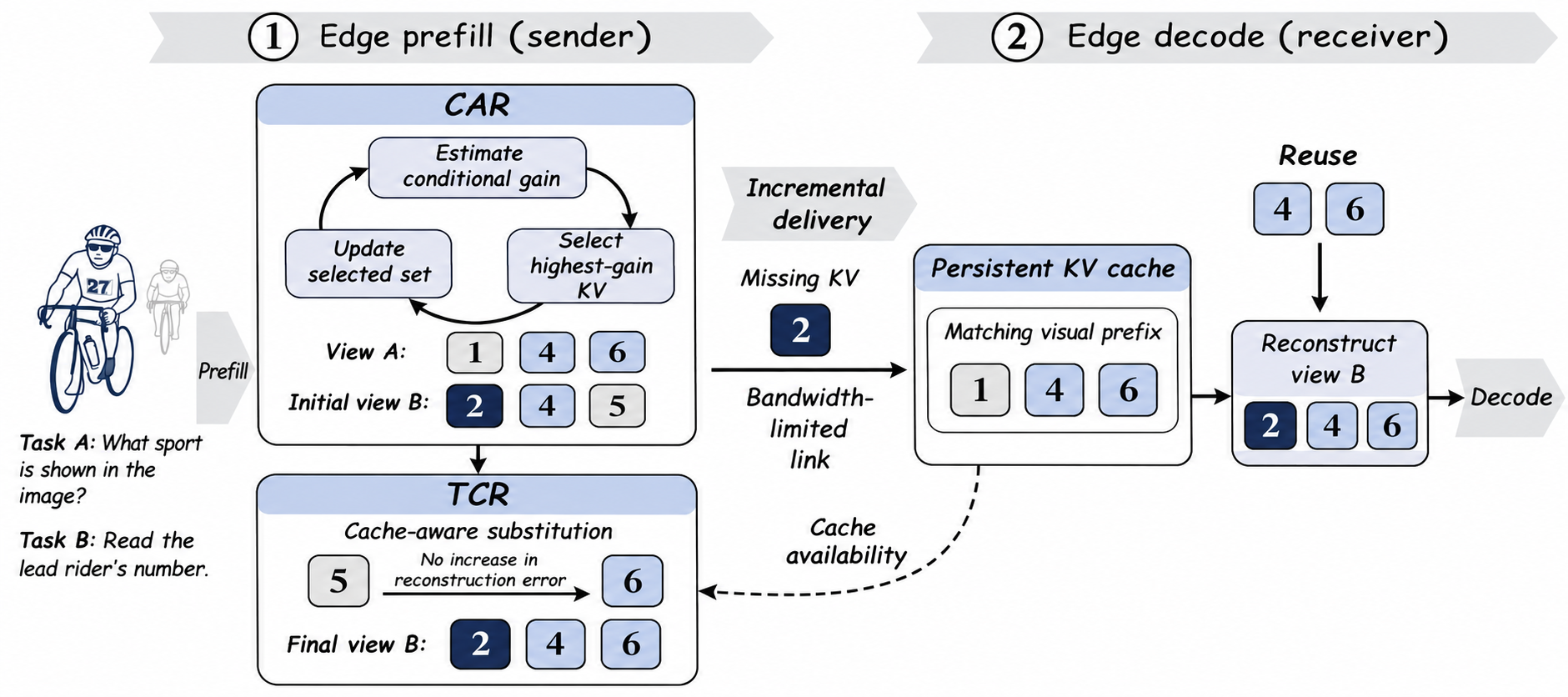}
    \caption{Overview of the proposed framework. CAR selects
    visual KV entries based on their conditional reconstruction
    gains. TCR exploits cached KV states and incrementally
    delivers the missing entries.}
    \label{fig:system_overview}
\end{figure*}

We therefore develop \emph{Task-Conditional KV Reuse (TCR)},
as illustrated in Fig.~\ref{fig:system_overview}.
TCR identifies reusable KV entries at the decoding node
and uses them to refine the visual KV selection obtained
by CAR. Only the KV entries unavailable at the decoding
node are transmitted for each subsequent query.

\subsection{Prefix Residency Tracking and Verification}
\label{sec:tcr-prefix}

Under causal attention, the KV states of an unchanged
prefix remain invariant when new tokens are appended.
This allows successive queries sharing the same visual
prefix to reuse previously computed KV entries.
TCR verifies that the model weights, KV precision,
image preprocessing, preceding context, and positional
information are consistent across requests.

Within each session, the prefill worker maintains a lookup
table indexed by layer $l$ and original sequence position $i$,
which records the corresponding cache slots at the decoding
node.

TCR also supports the reuse of nonvisual KV entries,
including system prompts, image delimiters, and shared
query prefixes. The sender identifies the common token
prefix and verifies that the cached BF16 KV states match
those of the current request. Previously delivered entries
are retained in a persistent buffer throughout the session,
while only the entries required by the current query
participate in attention computation.

\subsection{Cache-Aware Visual Substitution}
\label{sec:tcr-selection}

At layer $l$, let $\mathcal{S}_l$ denote the visual KV
positions selected by CAR and $\mathcal{H}_l$ denote
the verified KV positions cached at the decoding node.
Entries in $\mathcal{S}_l \cap \mathcal{H}_l$ can be
directly reused, while those in
$\mathcal{S}_l \setminus \mathcal{H}_l$
require transmission.

Some of the uncached entries can be replaced with cached
visual entries that provide similar attention reconstruction
quality. Such replacements reduce the number of KV entries
to be transmitted without changing the active KV budget.

Let
$\mathcal{U}_l \subseteq \mathcal{S}_l \setminus \mathcal{H}_l$
denote the uncached visual entries eligible for replacement,
excluding fixed anchor tokens, and let
$\mathcal{W}_l \subseteq
(\mathcal{H}_l \cap \mathcal{V}_l) \setminus \mathcal{S}_l$
denote the cached visual entries outside the current selection.

Removal candidates $u \in \mathcal{U}_l$ are ranked in
ascending order of
$\mathcal{E}_l(\mathcal{S}_l \setminus \{u\})$,
and addition candidates $w \in \mathcal{W}_l$ are ranked
in ascending order of
$\mathcal{E}_l(\mathcal{S}_l \cup \{w\})$,
where $\mathcal{E}_l$ is the attention reconstruction error
defined in~\eqref{eq:car_error}.

Let $U_k$ and $W_k$ denote the first $k$ entries in the
respective ranked lists, and let
$m=\min(|\mathcal{U}_l|,|\mathcal{W}_l|)$.
Replacing $U_k$ with $W_k$ yields a new visual KV subset
$\mathcal{S}_l(k)$ and avoids the transmission of $k$
KV entries.

We introduce a tolerance parameter $\rho \geq 0$ to
control the allowable relative increase in attention
reconstruction error with respect to the original CAR
selection. The number of replacements is determined by
\begin{equation}
\begin{aligned}
\mathcal{S}_l(k)
&= (\mathcal{S}_l \setminus U_k) \cup W_k, \\
k^\star
&= \max\bigl\{
k \in \{0,\ldots,m\} : \\
&\quad \mathcal{E}_l(\mathcal{S}_l(k))
\leq (1+\rho)\mathcal{E}_l(\mathcal{S}_l)
\bigr\}.
\end{aligned}
\label{eq:tcr-exchange}
\end{equation}

Exact incremental delivery is a special case of TCR with
$k^\star=0$, where only matching KV entries are reused.
When $\rho=0$, TCR additionally permits cached substitutions
that do not increase the reconstruction error.
Increasing $\rho$ expands the feasible substitution set,
allowing TCR to trade attention reconstruction fidelity
for reduced KV transmission.

Since multiple replacements jointly affect attention
normalization, we evaluate the reconstruction error of
each candidate subset $\mathcal{S}_l(k)$.
Using the accumulated attention weights and weighted
value sums, the $m$ candidate subsets can be evaluated
in $\mathcal{O}(m)$ incremental update steps.
The final visual KV subset is
$\mathcal{S}_l^\star=\mathcal{S}_l(k^\star)$.
If $k^\star=0$, the original CAR selection is retained.

\subsection{Incremental KV Delivery and View Assembly}
\label{sec:tcr-delivery}

The KV entries required by the current query at layer
$l$ consist of the retained nonvisual positions
$\mathcal{C}_l$ and the final visual selection
$\mathcal{S}_l^\star$, i.e.,
$\mathcal{R}_l=\mathcal{C}_l\cup\mathcal{S}_l^\star$.
Only entries absent from the decoding node need to be
transmitted:
\begin{equation}
    \mathcal{M}_l
    = \mathcal{R}_l \setminus \mathcal{H}_l.
    \label{eq:incremental_delivery}
\end{equation}

The sender transmits the original BF16 KV pairs indexed
by $\mathcal{M}_l$ together with an index descriptor
that specifies how to assemble the required KV cache
from resident and newly received entries.

Compared with independently delivering the same selected
KV entries, the amount of KV payload saved is
\begin{equation}
    B_{\mathrm{saved}}
    =
    \sum_{l=1}^{L}
    b_l |\mathcal{R}_l \cap \mathcal{H}_l|,
    \label{eq:reuse_savings}
\end{equation}
where $b_l$ denotes the number of bytes per KV pair at
layer $l$. The index descriptor overhead is not included.

Let $\pi_l=\operatorname{sort}(\mathcal{R}_l)$ denote
the selected positions in their original sequence order.
Given the full prefill tensors
$(\mathbf{K}_l,\mathbf{V}_l)$, the assembled KV cache
at the decoding node satisfies
\begin{equation}
\begin{aligned}
    \widehat{\mathbf{K}}_l &= \mathbf{K}_l[\pi_l], \\
    \widehat{\mathbf{V}}_l &= \mathbf{V}_l[\pi_l].
\end{aligned}
\label{eq:exact_reconstruction}
\end{equation}

All selected KV entries retain their original BF16 values
and positional information, regardless of whether they
are reused or newly transmitted. KV entries not required
by the current query remain in the persistent buffer
for subsequent reuse.

\section{Experiments and Evaluation}
\subsection{Experimental Settings}
\label{sec:experimental_settings}

\noindent\textbf{Models.}
We evaluate our proposed CAR method on two representative
open-source vision-language models (VLMs), including
Qwen2.5-VL-7B-Instruct~\cite{bai2025qwen25vl} and
LLaVA-NeXT-7B~\cite{liu2024llavanext}.
These models adopt different multimodal architectures and
visual processing mechanisms, allowing us to evaluate the
generalizability of CAR across heterogeneous VLMs.
Specifically, Qwen2.5-VL employs a dynamic-resolution
vision encoder and multimodal rotary position embeddings,
whereas LLaVA-NeXT supports high-resolution image
understanding through its vision-language architecture.
All models are evaluated using their publicly available
pretrained weights without any additional fine-tuning.

\noindent\textbf{Datasets.}
We conduct experiments on four widely used visual
question-answering benchmarks, including
ChartQA~\cite{masry2022chartqa},
DocVQA~\cite{mathew2021docvqa},
TextVQA~\cite{singh2019textvqa}, and
VQAv2~\cite{goyal2017making}.
These benchmarks cover diverse visual understanding tasks
and require different levels of textual and visual reasoning.
Specifically, ChartQA evaluates chart understanding and
numerical reasoning, while DocVQA focuses on extracting
and reasoning over information from document images.
TextVQA emphasizes the recognition and understanding of
text embedded in natural images, whereas VQAv2 evaluates
general visual understanding and reasoning over everyday
scenes.
Following the standard evaluation protocols, we report
relaxed accuracy for ChartQA, average normalized
Levenshtein similarity (ANLS) for DocVQA, and
VQA accuracy for TextVQA and VQAv2.

\noindent\textbf{Comparisons.}
We compare CAR against four representative KV cache
eviction methods, including StreamingLLM~\cite{xiao2024efficient},
H$_2$O~\cite{zhang2023h2o}, CriticalKV~\cite{pmlr-v306-feng26j}, and
TGV-KV~\cite{liu2026tgv}.
StreamingLLM preserves initial attention-sink tokens
and a window of recent tokens to maintain stable
attention computation.
H$_2$O identifies important KV entries based on
accumulated attention scores and retains a combination
of heavy-hitter and recent tokens.
TGV-KV is a VLM-specific eviction method that exploits
text-vision interactions to allocate layer-wise budgets
and rank multimodal KV importance. CriticalKV estimates the impact of KV eviction on
attention outputs by jointly considering attention
weights, value states, and output projection matrices.
Unlike these methods, CAR evaluates the conditional
contribution of visual KV entries with respect to the
currently retained set, aiming to minimize the
task-conditioned attention-output distortion.
We additionally include the original models without
KV eviction, denoted as Full KV, as the reference
for evaluating quality preservation.

\noindent\textbf{Implementation Details.}
We implement CAR as a training-free, post-prefill KV
eviction method. The full KV cache is first constructed
during prefill, after which visual KV entries are selected
according to their conditional contribution to
attention-output fidelity.
Following the text-preserving design of TGV-KV, we
retain nonvisual KV entries and perform visual KV
selection under the prescribed layer-wise budgets.
CAR refines the visual KV selection in designated
layers, while the remaining layers follow the
original TGV-KV selection policy.

For a fair comparison, all methods are evaluated
using the same model checkpoints, input prompts,
image preprocessing configurations, and decoding
settings for each backbone.
We consider KV cache retention budgets of
5\%, 10\%, 15\%, and 20\% relative to the
original full KV cache.
Since StreamingLLM and H$_2$O were originally
developed for text-only LLMs, we adapt their
eviction policies to the visual KV selection setting
while preserving the same mandatory nonvisual
KV entries.
The KV cache is maintained in 16-bit precision
without additional quantization.
We report task accuracy together with the actual
retained KV cache size to evaluate the tradeoff
between task accuracy and KV memory requirements.

We apply CAR to the top-$L_c$ eligible layers ranked
by their text-to-vision attention mass, with $L_c=8$.
For each selected layer $l$, we retain the top
$\min\{N_v,\max\{32,4B_l\}\}$ visual KV candidates
according to their text-guided importance scores,
where $N_v$ and $B_l$ denote the number of visual
tokens and the layer-wise visual KV budget,
respectively. All TGV-KV selections are included
to handle score ties. We use up to the last $N_q=8$
textual queries following the visual tokens and set
$\epsilon=10^{-6}$ for numerical stability.
The remaining layers follow TGV-KV.
These settings are fixed across all experiments.
\subsection{Accuracy Results}
As shown in Table~\ref{tab:c1_qwen_main}, CAR achieves
notable accuracy gains under tight KV budgets and remains
competitive with existing eviction methods as the budget
increases. The advantage is most evident under aggressive KV reduction. At the 5\% retention budget, CAR improves over TGV-KV by 2.04 percentage points on ChartQA, 3.25 points on DocVQA, and 1.74 points on TextVQA. In particular, DocVQA improves from 77.79\% ANLS with TGV-KV to 81.04\% with CAR, while both methods retain the same amount of BF16 KV state. This result indicates that, when only a small fraction of the visual KV cache can be preserved, the choice of which visual states to retain becomes increasingly important.

The gains generally decrease as the KV budget becomes less restrictive. For example, the improvement over TGV-KV on DocVQA decreases from 3.25 points at 5\% retention to 0.88, 0.38, and 0.26 points at 10\%, 15\%, and 20\%, respectively. A similar trend appears on ChartQA and TextVQA. This behavior is consistent with the design motivation of CAR: under a tight budget, static importance scores are more likely to retain visually redundant states, whereas repeatedly recomputing the conditional marginal utility can allocate the limited budget to complementary KV entries. As the retained set becomes larger, more informative states are preserved by both CAR and TGV-KV, reducing the room for further improvement.

CAR also exhibits a favorable quality-retention trend as the available KV budget increases. On DocVQA, its ANLS rises monotonically from 81.04\% at 5\% retention to 88.97\% at 20\%, approaching the Full-KV score of 90.30\%. TextVQA shows a similar progression from 69.39\% to 75.27\%, compared with 76.29\% using the full cache. On ChartQA, CAR reaches 78.88\% with only 10\% KV retention and remains at approximately 78.96\% for the 15\% and 20\% settings, which is comparable to the 78.60\% Full-KV reference. We do not interpret the small numerical excess over Full KV as evidence that eviction intrinsically improves task accuracy; rather, it indicates that the selected visual KV subset can preserve essentially all task-relevant information for this benchmark.

The benefit is more limited on VQAv2. CAR remains competitive with TGV-KV across all budgets, but the differences are small: the gains are only 0.05, 0.20, $-0.003$, and 0.15 percentage points at 5\%, 10\%, 15\%, and 20\%, respectively. Thus, VQAv2 provides evidence that CAR does not universally yield large improvements when the underlying task is less sensitive to the detailed composition of the retained visual KV set. Importantly, the near-tie at the 15\% budget also shows that the proposed method should be viewed as improving budget efficiency rather than guaranteeing a strict accuracy gain at every individual operating point.

Overall, the results show that CAR is most effective in the regime for which it is designed: visually demanding workloads under stringent KV budgets. Its strongest gains appear on ChartQA, DocVQA, and TextVQA when only 5\%--10\% of the original KV state can be retained, whereas the advantage naturally narrows as the budget increases or when the task is less sensitive to visual KV selection. 


The results on LLaVA-NeXT-Mistral-7B further demonstrate that the effectiveness of CAR is not specific to the Qwen2.5-VL architecture. On ChartQA and DocVQA, CAR achieves the highest point estimate among all evaluated eviction methods at every KV retention budget. The advantage is again most visible under aggressive compression. At the 5\% retention budget, CAR improves over TGV-KV by 1.04 percentage points on ChartQA and 0.48 points on DocVQA, increasing relaxed accuracy from 35.32\% to 36.36\% and ANLS from 58.36\% to 58.84\%, respectively. As the budget increases, the gap progressively narrows: on ChartQA, the improvement decreases from 1.04 points at 5\% to 0.76, 0.48, and 0.28 points at 10\%, 15\%, and 20\%, while on DocVQA it decreases from 0.48 to 0.31, 0.15, and 0.03 points. This trend closely mirrors the observations on Qwen2.5-VL, providing cross-architecture evidence that conditional marginal-utility estimation is particularly beneficial when the retained visual KV set is small.

A similar but weaker pattern is observed on TextVQA and VQAv2. On TextVQA, CAR improves over TGV-KV by 0.27 points at the 5\% budget and remains nearly identical at higher retention rates; the two methods differ by only 0.01--0.05 points from 10\% to 20\%, with TGV-KV marginally higher at 15\%.

\begin{table*}[!t]
\centering
\caption{Accuracy results on visual question-answering benchmarks.
Vanilla denotes the unpruned full KV cache. Percentages indicate the
target total post-prefill BF16 KV retention rates, with matched retained
bytes across eviction methods. The best score among eviction methods
at each budget is highlighted in bold.}
\label{tab:c1_qwen_main}
\footnotesize
\setlength{\tabcolsep}{3.1pt}
\renewcommand{\arraystretch}{1.12}

\resizebox{\textwidth}{!}{%
\begin{tabular}{lcccccccccccccccc}
\toprule
\multirow{2}{*}{\textbf{Methods}}
& \multicolumn{4}{c}{\textbf{DocVQA} (ANLS$\uparrow$)}
& \multicolumn{4}{c}{\textbf{ChartQA} (Relaxed Acc.$\uparrow$)}
& \multicolumn{4}{c}{\textbf{TextVQA} (VQA Acc.$\uparrow$)}
& \multicolumn{4}{c}{\textbf{VQAv2} (VQA Acc.$\uparrow$)} \\
\cmidrule(lr){2-5}
\cmidrule(lr){6-9}
\cmidrule(lr){10-13}
\cmidrule(lr){14-17}
& 5\% & 10\% & 15\% & 20\%
& 5\% & 10\% & 15\% & 20\%
& 5\% & 10\% & 15\% & 20\%
& 5\% & 10\% & 15\% & 20\% \\
\midrule

\multicolumn{17}{c}{\textit{Qwen2.5-VL-7B-Instruct}} \\
\midrule

Vanilla (Full KV)
& \textcolor{gray}{90.30}
& \textcolor{gray}{90.30}
& \textcolor{gray}{90.30}
& \textcolor{gray}{90.30}
& \textcolor{gray}{78.60}
& \textcolor{gray}{78.60}
& \textcolor{gray}{78.60}
& \textcolor{gray}{78.60}
& \textcolor{gray}{76.29}
& \textcolor{gray}{76.29}
& \textcolor{gray}{76.29}
& \textcolor{gray}{76.29}
& \textcolor{gray}{78.830}
& \textcolor{gray}{78.830}
& \textcolor{gray}{78.830}
& \textcolor{gray}{78.830} \\

StreamingLLM
& 38.04 & 43.10 & 49.23 & 54.76
& 60.28 & 65.36 & 68.00 & 71.52
& 45.66 & 53.20 & 58.33 & 62.15
& 76.630 & 77.713 & 77.947 & 78.173 \\

H$_2$O
& 43.35 & 50.80 & 61.00 & 70.09
& 55.04 & 57.24 & 58.24 & 59.60
& 59.06 & 63.10 & 65.60 & 66.76
& 77.127 & 77.030 & 76.800 & 77.147 \\

CriticalKV
& 67.62 & 84.79 & 87.46 & 88.37
& 49.76 & 76.80 & \textbf{79.68} & \textbf{80.08}
& 55.54 & 71.49 & 73.82 & 74.49
& 71.187 & 77.700 & \textbf{77.997} & \textbf{78.320} \\

TGV-KV
& 77.79 & 86.50 & 88.21 & 88.71
& 67.44 & 78.64 & 78.84 & 78.12
& 67.65 & 73.62 & 74.66 & 75.13
& 77.497 & 77.793 & 77.973 & 78.067 \\

\rowcolor{CARBlue}
\textbf{CAR (Ours)}
& \textbf{81.04}
& \textbf{87.38}
& \textbf{88.59}
& \textbf{88.97}
& \textbf{69.48}
& \textbf{78.88}
& 78.96
& 78.96
& \textbf{69.39}
& \textbf{74.00}
& \textbf{75.04}
& \textbf{75.27}
& \textbf{77.547}
& \textbf{77.990}
& 77.970
& 78.220 \\

\midrule

\multicolumn{17}{c}{\textit{LLaVA-NeXT-Mistral-7B}} \\
\midrule

Vanilla (Full KV)
& \textcolor{gray}{63.581}
& \textcolor{gray}{63.581}
& \textcolor{gray}{63.581}
& \textcolor{gray}{63.581}
& \textcolor{gray}{38.360}
& \textcolor{gray}{38.360}
& \textcolor{gray}{38.360}
& \textcolor{gray}{38.360}
& \textcolor{gray}{65.620}
& \textcolor{gray}{65.620}
& \textcolor{gray}{65.620}
& \textcolor{gray}{65.620}
& \textcolor{gray}{81.152}
& \textcolor{gray}{81.152}
& \textcolor{gray}{81.152}
& \textcolor{gray}{81.152} \\

StreamingLLM
& 27.917 & 29.512 & 31.380 & 33.203
& 18.720 & 17.960 & 18.120 & 17.720
& 43.094 & 44.398 & 46.160 & 47.412
& 80.037 & 80.037 & 80.091 & 79.781 \\

H$_2$O
& 25.010 & 30.269 & 34.127 & 37.610
& 14.480 & 14.040 & 14.960 & 18.160
& 46.224 & 50.590 & 54.738 & 58.186
& 76.618 & 77.258 & 79.214 & 78.976 \\

CriticalKV
& 56.567 & 60.738 & 61.936 & 62.500
& 34.200 & 36.360 & 37.640 & 37.880
& 62.290 & 64.490 & 65.106 & 65.208
& 80.047 & 80.190 & 80.203 & 80.107 \\

TGV-KV
& 58.360 & 61.448 & 62.301 & 62.835
& 35.320 & 37.040 & 37.520 & 37.840
& 63.896 & 65.088 & \textbf{65.398} & 65.494
& 80.530 & 80.603 & \textbf{80.658} & 80.658 \\

\rowcolor{CARBlue}
\textbf{CAR (Ours)}
& \textbf{58.843}
& \textbf{61.756}
& \textbf{62.447}
& \textbf{62.863}
& \textbf{36.360}
& \textbf{37.800}
& \textbf{38.000}
& \textbf{38.120}
& \textbf{64.168}
& \textbf{65.102}
& 65.346
& \textbf{65.526}
& \textbf{80.713}
& \textbf{80.713}
& \textbf{80.658}
& \textbf{80.731} \\

\bottomrule
\end{tabular}%
}

\vspace{1mm}

\end{table*}

\subsection{Task-Conditional KV Reuse}
\label{sec:c2_exact_reuse}
\label{sec:tcr-communication}
\label{sec:car-kv-edge}

\begin{figure}[!t]
    \centering
    \includegraphics[width=0.95\columnwidth]
    {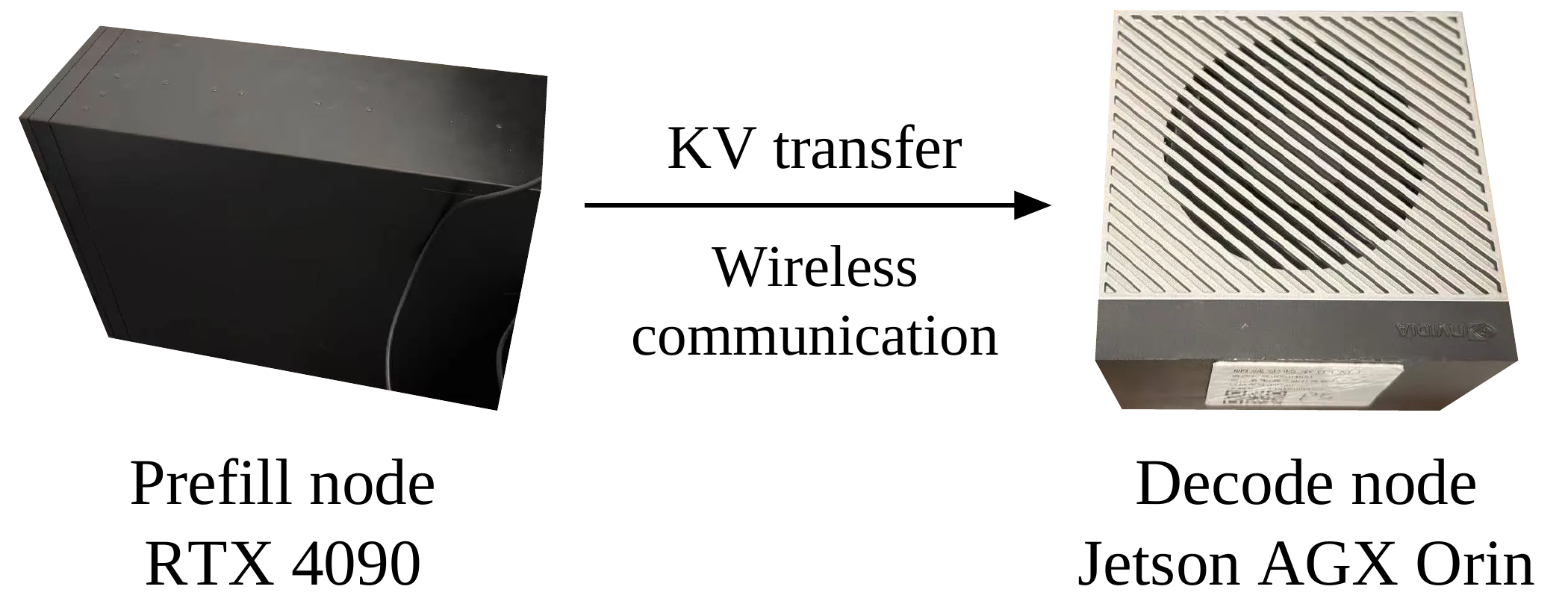}
\caption{Wireless edge testbed for CAR-KV with
an RTX 4090 prefill node and a Jetson AGX Orin
decoding node.}
    \label{fig:testbed}
\end{figure}

As shown in Fig.~\ref{fig:testbed}, we deploy
Qwen2.5-VL-7B-Instruct in BF16 on a heterogeneous
edge testbed consisting of an RTX 4090 prefill
worker and a Jetson AGX Orin decode worker with
64~GB of unified memory.
The two nodes communicate over a Wi-Fi network.
We limit the link rate to 20 or 50~Mbit/s and
configure an RTT of approximately 20~ms. We evaluate 30 held-out DocVQA
images, each with three independent questions (Q1--Q3) sharing the
same image-first prefix. The questions are processed sequentially,
and the decoder cache is initially empty for each image. All methods
reuse the visual prefix on the prefill worker. We use greedy decoding
with a 16-token output limit.

We first compare three KV delivery strategies in a common PyTorch implementation. \emph{Dense Prefix} transfers
the complete KV cache for Q1 and reuses valid prefix entries for
subsequent questions. \emph{Independent} applies CAR and transfers the
selected KV cache separately for each question. \emph{TCR} applies CAR
and incrementally delivers missing visual and nonvisual KV entries,
with cache-aware substitution under the reconstruction constraint. Independent and TCR use the same 10\% active KV budget.
We set $\rho=0$ unless otherwise stated. Their comparison measures the benefit of retaining previously
transferred entries at the decoder, while Dense Prefix represents
the conventional approach of retaining the complete shared prefix.

\begin{figure}[!t]
  \centering
  \includegraphics[width=\columnwidth]{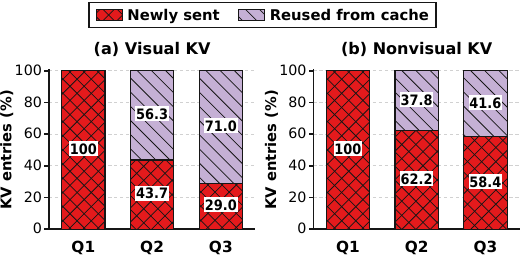}
  \caption{Composition of the (a) visual and (b) nonvisual KV states under TCR.
  Fractions are calculated over active layer--position pairs.}
  \label{fig:tcr-composition}
\end{figure}

\textit{KV reuse and communication overhead.}
With an empty decoder cache, Q1 transmits every selected entry.
On Q2 and Q3, the decoder supplies 56.35\% and 71.03\% of active
visual entries, respectively (Fig.~\ref{fig:tcr-composition}).
Even on Q3, 28.97\% of the visual entries must be delivered
because the selected positions depend on the question.
The corresponding nonvisual hit rates are 37.78\% and 41.60\%.
Across all 60 follow-ups, 28.4\% of the 94,703 reused
layer--position pairs come from the shared nonvisual prefix.
At 2,048 bytes per pair, the combined reuse saves 6.47~MB
of KV payload per image.

\begin{figure}[!t]
  \centering
  \includegraphics[width=\columnwidth]{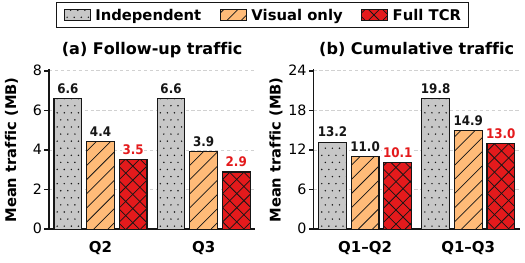}
  \caption{Mean forward link traffic across the two link rates for
  (a) individual follow-ups and (b) cumulative transfers through Q2 and Q3.}
  \label{fig:tcr-traffic}
\end{figure}

\begin{figure}[!t]
  \centering
  \includegraphics[width=\columnwidth]{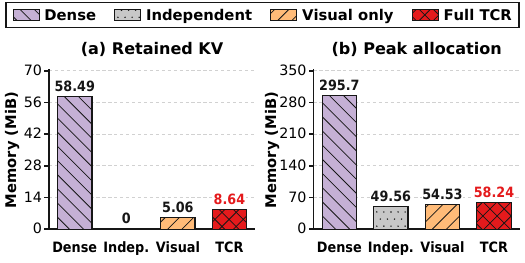}
  \caption{Median decoder memory at Q3. We report (a) persistent KV immediately
  before Q3 and (b) peak GPU allocation during Q3 above the idle
  model baseline.}
  \label{fig:tcr-memory}
\end{figure}

The visual-only control in Figs.~\ref{fig:tcr-traffic} and~\ref{fig:tcr-memory} applies the same visual substitutions as TCR and resends all nonvisual entries. Extending reuse to the full prefix reduces mean session traffic by a further 12.9\%, at the cost of 3.58~MiB of additional retained KV before Q3.

Fig.~\ref{fig:tcr-traffic} reports the mean forward link traffic,
including KV payload and protocol overhead, across both link rates.
Independent transmits approximately 6.6~MB for each question,
whereas TCR reduces the transfer to 3.51~MB on Q2 and 2.89~MB on
Q3. The reduction in transfer size follows the increasing fraction
of cached KV entries in Fig.~\ref{fig:tcr-composition}. The cumulative
traffic decreases from 13.19 to 10.12~MB after two questions, and from
19.78 to 13.00~MB after three questions. Accordingly, the relative
saving increases from 23.3\% to 34.3\% as more questions are served.

Dense Prefix sends 62.96~MB on Q1 and about 1.8~MB per
follow-up. TCR sends 6.60~MB initially and delivers additional
entries as needed. Including Q1, the three-question transfer
falls from 66.56 to 13.00~MB, an 80.5\% reduction.

\begin{figure}[!t]
  \centering
  \includegraphics[width=\columnwidth]{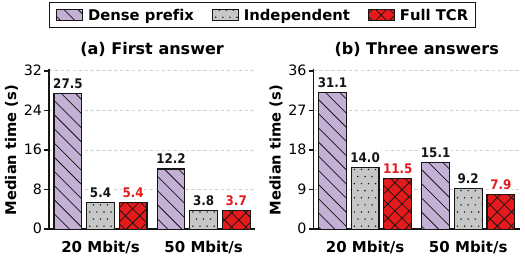}
  \caption{Median complete-answer latency for (a) the first question
  and (b) the three-question session at different link rates.}
  \label{fig:tcr-latency}
\end{figure}

\textit{Answer latency and decoder memory.}
We measure complete-answer latency from the start of request processing
at the prefill worker until the return of the complete answer.
Session latency sums the three request latencies, excluding pauses
between requests. As shown in Fig.~\ref{fig:tcr-latency}(a), Dense
Prefix requires 27.45~s for Q1 at 20~Mbit/s and 12.16~s at
50~Mbit/s. Independent and TCR exhibit similar first-answer latencies
at each link rate, approximately 5.4~s and 3.8~s, respectively.
The smaller transfer resulting from CAR accounts for the initial
latency reduction. The additional benefit of TCR appears when
the decoder has accumulated reusable entries.

For the follow-up requests, the median complete-answer latency
(pooled over Q2 and Q3) decreases from 4.28 to 2.89~s at 20~Mbit/s
and from 2.61 to 2.04~s at 50~Mbit/s relative to Independent.
Fig.~\ref{fig:tcr-latency}(b) shows that the median session latency
decreases from 14.03 to 11.47~s and from 9.15 to 7.89~s at the two
link rates, corresponding to reductions of 18.2\% and 13.8\%.
When sessions are paired by image, the median time saved grows
from 1.16~s after Q2 to 2.67~s after Q3 at 20~Mbit/s, and from
0.52 to 1.16~s at 50~Mbit/s. All 30 images have shorter
three-question sessions with TCR at both link rates.
The 95\% confidence intervals from 20,000 image-level bootstrap resamples for the
three-question savings are 2.50--2.74~s and 1.04--1.25~s, respectively.

The dependence on bandwidth can be explained by the amount of
traffic avoided. Transmitting the approximately 6.78~MB saved per
session would require 2.71~s at 20~Mbit/s and 1.08~s at 50~Mbit/s,
using the nominal link rates. These estimates are close to the
measured paired time savings. Thus, the same amount of reused
state yields a larger latency benefit when bandwidth is limited.
The upper tail of request latency changes little
relative to Independent. The 95th percentile is 5.82 versus
5.63~s at 20~Mbit/s, and 4.07 versus 4.05~s at 50~Mbit/s.
The five slowest requests at each rate are first questions for
both methods, for which the decoder cache is initially empty.

Dense Prefix returns follow-ups faster than TCR (1.84 and
1.36~s at the two rates). Its initial transfer raises the
median session time to 31.06 and 15.12~s, respectively.

The median active prompt occupies 5.71~MiB with CAR and
57.12~MiB without eviction. TCR also retains 8.64~MiB before
Q3, compared with 58.49~MiB for Dense Prefix, an 85.2\%
reduction (Fig.~\ref{fig:tcr-memory}). The peak PyTorch
allocation above the idle model includes this retained state.
It falls from 295.70~MiB for Dense Prefix to 58.24~MiB for TCR.
Compared with Independent, TCR uses an additional 8.68~MiB
at the peak to avoid one third of the forward traffic.

TCR and Independent produce identical answer tokens on all
90 questions and score 85.56 ANLS. Dense Prefix scores 89.78.
The 4.22-point gap is already present with independent CAR
delivery at the same 10\% budget.

\subsection{Computational Overhead}
\label{sec:tcr-overhead}

We repeat the 10\% configuration alongside a 5\% budget on
the same 30 images to measure how the selection cost changes
as fewer entries are retained. The realized budgets average
4.996\% and 9.991\% of the unpruned prompt KV bytes.
Table~\ref{tab:tcr-overhead} reports mean times over the
90 requests at each operating point. For each stage, we
divide its total time by the sum of the complete-answer
latencies. This weights each request by its duration and
makes the stage shares additive.

\begin{table}[!t]
\centering
\caption{Time per request in ms and share of complete-answer
time in parentheses (\%). TCR uses $\rho=0$.}
\label{tab:tcr-overhead}
\scriptsize
\setlength{\tabcolsep}{2pt}
\begin{tabular*}{\columnwidth}{@{\extracolsep{\fill}}lrrrr@{}}
\toprule
&\multicolumn{2}{c}{5\% KV budget}&\multicolumn{2}{c}{10\% KV budget}\\
\cmidrule(lr){2-3}\cmidrule(lr){4-5}
Stage & 20\,Mb/s & 50\,Mb/s & 20\,Mb/s & 50\,Mb/s\\
\midrule
Prep./prefill &841.6 (29.5)&820.8 (37.3)&852.3 (22.3)&843.1 (31.1)\\
\rowcolor[HTML]{DCE8FA}
CAR selection &114.5 (4.0)&109.8 (5.0)&298.7 (7.8)&292.9 (10.8)\\
Substitution &12.7 (0.4)&12.1 (0.6)&15.0 (0.4)&14.5 (0.5)\\
Prefix lookup &11.8 (0.4)&13.3 (0.6)&14.2 (0.4)&17.1 (0.6)\\
Packing/checks &11.3 (0.4)&11.0 (0.5)&24.0 (0.6)&18.8 (0.7)\\
Payload receive &1031.1 (36.1)&415.0 (18.9)&1724.7 (45.2)&692.0 (25.6)\\
KV installation &101.9 (3.6)&87.5 (4.0)&158.9 (4.2)&110.9 (4.1)\\
Decoding &650.7 (22.8)&649.5 (29.6)&638.9 (16.7)&636.1 (23.5)\\
Other &81.5 (2.9)&78.5 (3.6)&88.4 (2.3)&83.1 (3.1)\\
\midrule
Total (ms)&2857.1&2197.5&3815.2&2708.5\\
\bottomrule
\end{tabular*}
\end{table}

\textit{Effect of the KV budget.}
At 20~Mbit/s, reducing the budget from 10\% to 5\% shortens
CAR selection from 298.7 to 114.5~ms. CAR updates the
remaining candidates after each selection, so a smaller
budget also reduces the number of gain updates. The time
spent receiving the payload falls by 693.6~ms, accounting
for about 72\% of the 958.1~ms reduction in mean request
time. At 50~Mbit/s, the receive-time reduction falls to
277.0~ms, while selection still saves 183.1~ms. Consequently,
selection contributes a larger fraction of the time saved
by reducing the budget on the faster link.

\textit{Cost of reuse.}
We exclude substitution from the CAR timer and account for
prefix lookup separately from packing. Together, substitution
and lookup take 24.5--31.6~ms per request across the four
configurations. Payload reception includes waiting and copying
on the Jetson. Other time includes control messages, answer
return, and residual overhead. At 10\%, the share of CAR
selection rises from 7.83\% to 10.81\% as the link rate
increases, primarily because the receive interval shortens.
The corresponding shares at 5\% are 4.01\% and 5.00\%.
At 10\%, CAR selection and substitution together take
approximately 941 and 922~ms per three-question session,
or 8.22\% and 11.34\% of the respective mean session times.
Both Independent and TCR incur the selection cost, so their
paired comparison measures the return from reuse after paying
for substitution and cache management.

\subsection{Impact of Reconstruction Error Tolerance}
\label{sec:tcr-substitution}

At the 10\% budget, we vary the relative reconstruction
error allowed for a substitution. For the original CAR set
$\mathcal{S}_l$ and its proposed replacement
$\widetilde{\mathcal{S}}_l$, the acceptance rule is
$\mathcal{E}_l(\widetilde{\mathcal{S}}_l)\leq
(1+\rho)\mathcal{E}_l(\mathcal{S}_l)$.
The exact incremental control ($\Delta$) disables substitution
and retains full prefix reuse. It isolates the effect of
changing the selected positions from that of reusing exact
matches.

\begin{table}[!t]
\centering
\caption{Substitution at 10\% retention. Hits are the fraction of
active visual entries reused across Q2 and Q3. Traffic averages
both rates. Median session times are given in rate order.}
\label{tab:tcr-rho}
\footnotesize
\setlength{\tabcolsep}{3pt}
\begin{tabular*}{\columnwidth}{@{\extracolsep{\fill}}lrrrrr@{}}
\toprule
Policy & Hits (\%) & MB/image & \multicolumn{2}{c}{Time (s)} & ANLS\\
\cmidrule(lr){4-5}
 & & & 20\,Mb/s & 50\,Mb/s & \\
\midrule
$\Delta$ &63.31&13.03&11.36&8.14&85.56\\
\rowcolor[HTML]{DCE8FA}
$\rho=0$ &63.63&13.00&11.42&8.09&85.56\\
$\rho=1\%$ &65.51&12.86&11.39&8.05&86.30\\
$\rho=5\%$ &67.93&12.67&11.33&8.06&84.74\\
$\rho=10\%$ &69.46&12.56&11.22&8.02&84.55\\
\bottomrule
\end{tabular*}
\end{table}

Table~\ref{tab:tcr-rho} illustrates how the reconstruction error tolerance
$\rho$ controls KV reuse and communication overhead.
TCR includes exact incremental delivery as a special case
when no cached substitution is performed.
With $\rho=0$, TCR achieves a visual KV reuse rate close to
that of exact incremental delivery, since the CAR-selected
subset already exhibits low reconstruction error.
As $\rho$ increases, more cached entries become eligible
for substitution, increasing the visual KV reuse rate
from 63.63\% to 69.46\% and further reducing cumulative
KV traffic. TCR thus provides a flexible trade-off between
communication overhead and reconstruction fidelity.

Increasing $\rho$ from zero to 10\% raises visual reuse by
5.83 percentage points but reduces total traffic by only
3.4\%. Substitution affects visual misses on follow-ups,
leaving Q1 and the nonvisual prefix outside its scope.
At 20 and 50~Mbit/s, the paired median savings over
$\rho=0$ are 146 and 90~ms, respectively, at a cost of
1.01 ANLS points. The highest observed ANLS occurs at
$\rho=1\%$, where only three of the 90 answers change.
We retain $\rho=0$ as the primary setting because it
preserves the per-layer reconstruction error bound.

\subsection{Comparison with Native Prefix Caching}
\label{sec:tcr-native}
We deploy vLLM~0.20.0 with automatic prefix caching and
MooncakeConnector~\cite{qin2025mooncake}, and SGLang~0.5.15~\cite{sglang} with decode-side
RadixAttention caching, on the same RTX 4090 and Jetson.
Both use Mooncake over TCP. We use the same 90 prompts
and generation limit as in the budget sweep. Each session
starts with a decoder cache reset. For vLLM, we separate the
two runs of each image in the request order because the
prefill worker can retain outstanding blocks during reset.
No first request reports a prefill cache hit.

The native workers exchange traffic through a
private IP tunnel established over the Wi-Fi network. We count forward bytes at the tunnel
interface and time the paired prefill and decode requests
until both return. Our PyTorch path counts forward bytes on
the HTB-controlled segment of a TCP relay and times complete
answers at the sender. Both paths target a 20~ms RTT.
These comparisons include differences in serving software
and transport. We use CAR measurements from the same budget sweep here, with each configuration served serially.

\begin{figure}[!t]
\centering
\includegraphics[width=\columnwidth]{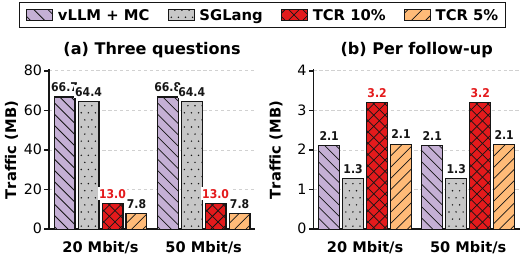}
\caption{Mean forward traffic for (a) a three-question session
and (b) one follow-up. MC denotes MooncakeConnector. Both TCR
configurations use $\rho=0$.}
\label{fig:native-bytes}
\end{figure}

\textit{Initial transfer and follow-up reuse.}
At 20~Mbit/s, vLLM and SGLang send 62.50 and 61.87~MB on
Q1, respectively. Their mean follow-up transfers fall to
2.12 and 1.28~MB, below the 3.20~MB required by TCR at
10\% (Fig.~\ref{fig:native-bytes}). SGLang therefore saves
about 3.84~MB over the two follow-ups relative to TCR.
This offsets only a small fraction of its additional
55.26~MB on Q1. Across the session, TCR at 10\% reduces
traffic by 80.5\% relative to vLLM and 79.8\% relative to
SGLang. The reductions are similar at 50~Mbit/s.

\begin{figure}[!t]
\centering
\includegraphics[width=\columnwidth]{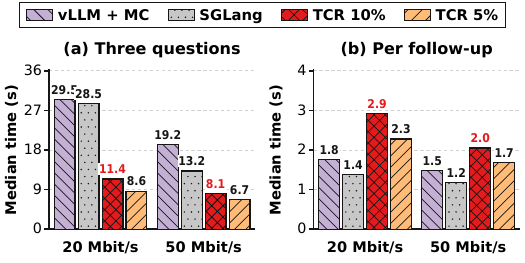}
\caption{Median complete-answer time for (a) the three answers
summed per image and (b) a single follow-up pooled across Q2
and Q3. Each rate includes 30 sessions per system.}
\label{fig:native-times}
\end{figure}

\textit{Latency and answer quality.}
At 20~Mbit/s, SGLang returns a follow-up in 1.39~s at
the median, compared with 2.93~s for TCR at 10\%.
Charging the initial transfer to the session reverses the
ordering (Fig.~\ref{fig:native-times}). Median session times
are 29.51~s for vLLM, 28.48~s for SGLang, and 11.42~s for
TCR. At 50~Mbit/s they are 19.22, 13.24, and 8.09~s.
Relative to SGLang, the paired median saving falls from
17.18~s to 5.14~s as transmission becomes faster.

The native configurations score 92.95 and 92.24 ANLS for
vLLM and SGLang, respectively. TCR at 10\% scores 85.56.
Reducing the budget to 5\% shortens the median session
to 8.64 and 6.73~s at the two rates, but lowers ANLS to
76.19. The additional latency saving therefore costs
9.37 ANLS points. The measured advantage of sparse delivery
is greatest for short sessions that pay for the initial
transfer over a constrained link. When the dense prefix
is already resident, both native systems deliver faster
follow-ups.
\section{Conclusion}

In this paper, we presented CAR-KV, a training-free framework 
for efficient visual KV selection and delivery in disaggregated 
edge VLM serving. To address the limitations of static importance 
ranking, CAR evaluates the marginal reconstruction contribution 
of each visual KV entry conditioned on the already retained 
states. Furthermore, TCR exploits reusable visual and nonvisual 
KV states across successive queries, incorporates cache 
availability into visual KV selection, and incrementally 
delivers the remaining missing entries.

Experiments across two VLM architectures and four visual 
question-answering benchmarks demonstrate that CAR better 
preserves inference quality under stringent KV budgets. 
In particular, CAR improves DocVQA ANLS by approximately 
3.3 percentage points over TGV-KV at a 5\% KV retention rate 
on Qwen2.5-VL-7B. System-level experiments on an RTX 
4090--Jetson AGX Orin testbed show that CAR-KV reduces 
cumulative forward traffic by 34.3\% compared with independent 
delivery and shortens three-query sessions by a paired median 
of 2.668~s at 20~Mbit/s. Compared with dense prefix reuse, 
CAR-KV reduces persistent KV storage by 85.2\%. These results 
demonstrate the benefits of exploiting intra-request visual 
redundancy and inter-request KV reuse for disaggregated edge 
VLM serving under constrained communication and memory resources.

Future work will investigate adaptive KV budget allocation 
and receiver-side cache management under dynamic network 
conditions, together with the integration of CAR-KV into 
VLM serving systems supporting concurrent requests.

\IEEEtriggeratref{22}
\bibliographystyle{IEEEtran}
\bibliography{reference}

@inproceedings{llava,
  author = {Haotian Liu and Chunyuan Li and Qingyang Wu and Yong Jae Lee},
  title = {{Visual Instruction Tuning}},
  booktitle = {NeurIPS},
  year = {2023},
  url = {https://arxiv.org/abs/2304.08485}
}

@inproceedings{vit,
  author = {Alexey Dosovitskiy and Lucas Beyer and Alexander Kolesnikov and Dirk Weissenborn and Xiaohua Zhai and Thomas Unterthiner and Mostafa Dehghani and Matthias Minderer and Georg Heigold and Sylvain Gelly and Jakob Uszkoreit and Neil Houlsby},
  title = {{An Image is Worth 16x16 Words: Transformers for Image Recognition at Scale}},
  booktitle = {ICLR},
  year = {2021},
  url = {https://arxiv.org/abs/2010.11929}
}

@inproceedings{attention,
  author = {Ashish Vaswani and Noam Shazeer and Niki Parmar and Jakob Uszkoreit and Llion Jones and Aidan N. Gomez and Lukasz Kaiser and Illia Polosukhin},
  title = {{Attention Is All You Need}},
  booktitle = {NeurIPS},
  year = {2017},
  url = {https://arxiv.org/abs/1706.03762}
}

@article{bai2025qwen25vl,
  author = {Shuai Bai and Keqin Chen and Xuejing Liu and Jialin Wang and Wenbin Ge and Sibo Song and Kai Dang and Peng Wang and Shijie Wang and Jun Tang and Humen Zhong and Yuanzhi Zhu and Mingkun Yang and Zhaohai Li and Jianqiang Wan and Pengfei Wang and Wei Ding and Zheren Fu and Yiheng Xu and Jiabo Ye and Xi Zhang and Tianbao Xie and Zesen Cheng and Hang Zhang and Zhibo Yang and Haiyang Xu and Junyang Lin and others},
  title = {{Qwen2.5-VL Technical Report}},
  journal = {arXiv preprint arXiv:2502.13923},
  year = {2025},
  url = {https://arxiv.org/abs/2502.13923}
}

@inproceedings{dist,
  author = {Yinmin Zhong and Shengyu Liu and Junda Chen and Jianbo Hu and Yibo Zhu and Xuanzhe Liu and Xin Jin and Hao Zhang},
  title = {{DistServe: Disaggregating Prefill and Decoding for Goodput-optimized Large Language Model Serving}},
  booktitle = {USENIX OSDI},
  year = {2024},
  url = {https://arxiv.org/abs/2401.09670}
}

@inproceedings{split,
  author = {Pratyush Patel and Esha Choukse and Chaojie Zhang and Aashaka Shah and Íñigo Goiri and Saeed Maleki and Ricardo Bianchini},
  title = {{Splitwise: Efficient generative LLM inference using phase splitting}},
  booktitle = {ACM/IEEE ISCA},
  year = {2024},
  url = {https://arxiv.org/abs/2311.18677}
}

@inproceedings{fastv,
  author = {Liang Chen and Haozhe Zhao and Tianyu Liu and Shuai Bai and Junyang Lin and Chang Zhou and Baobao Chang},
  title = {{An Image is Worth 1/2 Tokens After Layer 2: Plug-and-Play Inference Acceleration for Large Vision-Language Models}},
  booktitle = {ECCV},
  year = {2024},
  url = {https://arxiv.org/abs/2403.06764}
}

@inproceedings{visionzip,
  author = {Senqiao Yang and Yukang Chen and Zhuotao Tian and Chengyao Wang and Jingyao Li and Bei Yu and Jiaya Jia},
  title = {{VisionZip: Longer is Better but Not Necessary in Vision Language Models}},
  booktitle = {IEEE/CVF CVPR},
  year = {2025},
  url = {https://arxiv.org/abs/2412.04467}
}

@inproceedings{snap,
  author = {Yuhong Li and Yingbing Huang and Bowen Yang and Bharat Venkitesh and Acyr Locatelli and Hanchen Ye and Tianle Cai and Patrick Lewis and Deming Chen},
  title = {{SnapKV: LLM Knows What You are Looking for Before Generation}},
  booktitle = {NeurIPS},
  year = {2024},
  url = {https://arxiv.org/abs/2404.14469}
}

@article{pyramid,
  author = {Zefan Cai and Yichi Zhang and Bofei Gao and Yuliang Liu and Yucheng Li and Tianyu Liu and Keming Lu and Wayne Xiong and Yue Dong and Junjie Hu and Wen Xiao},
  title = {{PyramidKV: Dynamic KV Cache Compression based on Pyramidal Information Funneling}},
  journal = {arXiv preprint arXiv:2406.02069},
  year = {2024},
  url = {https://arxiv.org/abs/2406.02069}
}

@article{ada,
  author = {Yuan Feng and Junlin Lv and Yukun Cao and Xike Xie and S. Kevin Zhou},
  title = {{Ada-KV: Optimizing KV Cache Eviction by Adaptive Budget Allocation for Efficient LLM Inference}},
  journal = {arXiv preprint arXiv:2407.11550},
  year = {2024},
  url = {https://arxiv.org/abs/2407.11550}
}

@inproceedings{xiao2024efficient,
  author = {Guangxuan Xiao and Yuandong Tian and Beidi Chen and Song Han and Mike Lewis},
  title = {{Efficient Streaming Language Models with Attention Sinks}},
  booktitle = {ICLR},
  year = {2024},
  url = {https://arxiv.org/abs/2309.17453}
}

@inproceedings{zhang2023h2o,
  author = {Zhenyu Zhang and Ying Sheng and Tianyi Zhou and Tianlong Chen and Lianmin Zheng and Ruisi Cai and Zhao Song and Yuandong Tian and Christopher Ré and Clark Barrett and Zhangyang Wang and Beidi Chen},
  title = {{H$_2$O: Heavy-Hitter Oracle for Efficient Generative Inference of Large Language Models}},
  booktitle = {NeurIPS},
  year = {2023},
  url = {https://arxiv.org/abs/2306.14048}
}

@inproceedings{masry2022chartqa,
  author = {Ahmed Masry and Do Xuan Long and Jia Qing Tan and Shafiq Joty and Enamul Hoque},
  title = {{ChartQA: A Benchmark for Question Answering about Charts with Visual and Logical Reasoning}},
  booktitle = {Findings of the Association for Computational Linguistics: ACL},
  year = {2022},
  url = {https://arxiv.org/abs/2203.10244}
}

@inproceedings{mathew2021docvqa,
  author = {Minesh Mathew and Dimosthenis Karatzas and C.V. Jawahar},
  title = {{DocVQA: A Dataset for VQA on Document Images}},
  booktitle = {IEEE/CVF WACV},
  year = {2021},
  url = {https://arxiv.org/abs/2007.00398}
}

@inproceedings{singh2019textvqa,
  author = {Amanpreet Singh and Vivek Natarajan and Meet Shah and Yu Jiang and Xinlei Chen and Dhruv Batra and Devi Parikh and Marcus Rohrbach},
  title = {{Towards VQA Models That Can Read}},
  booktitle = {IEEE/CVF CVPR},
  year = {2019},
  url = {https://arxiv.org/abs/1904.08920}
}

@inproceedings{goyal2017making,
  author = {Yash Goyal and Tejas Khot and Douglas Summers-Stay and Dhruv Batra and Devi Parikh},
  title = {{Making the V in VQA Matter: Elevating the Role of Image Understanding in Visual Question Answering}},
  booktitle = {IEEE CVPR},
  year = {2017},
  url = {https://arxiv.org/abs/1612.00837}
}

@inproceedings{cachegen,
  author = {Yuhan Liu and Hanchen Li and Yihua Cheng and Siddhant Ray and Yuyang Huang and Qizheng Zhang and Kuntai Du and Jiayi Yao and Shan Lu and Ganesh Ananthanarayanan and Michael Maire and Henry Hoffmann and Ari Holtzman and Junchen Jiang},
  title = {{CacheGen: KV Cache Compression and Streaming for Fast Large Language Model Serving}},
  booktitle = {ACM SIGCOMM},
  year = {2024},
  url = {https://arxiv.org/abs/2310.07240}
}

@inproceedings{sglang,
  author = {Lianmin Zheng and Liangsheng Yin and Zhiqiang Xie and Chuyue Sun and Jeff Huang and Cody Hao Yu and Shiyi Cao and Christos Kozyrakis and Ion Stoica and Joseph E. Gonzalez and Clark Barrett and Ying Sheng},
  title = {{SGLang: Efficient Execution of Structured Language Model Programs}},
  booktitle = {NeurIPS},
  year = {2024},
  url = {https://arxiv.org/abs/2312.07104}
}

@article{tetri,
  author = {Cunchen Hu and Heyang Huang and Liangliang Xu and Xusheng Chen and Jiang Xu and Shuang Chen and Hao Feng and Chenxi Wang and Sa Wang and Yungang Bao and Ninghui Sun and Yizhou Shan},
  title = {{Inference without Interference: Disaggregate LLM Inference for Mixed Downstream Workloads}},
  journal = {arXiv preprint arXiv:2401.11181},
  year = {2024},
  url = {https://arxiv.org/abs/2401.11181}
}

@article{mem,
  author = {Cunchen Hu and Heyang Huang and Junhao Hu and Jiang Xu and Xusheng Chen and Tao Xie and Chenxi Wang and Sa Wang and Yungang Bao and Ninghui Sun and Yizhou Shan},
  title = {{MemServe: Context Caching for Disaggregated LLM Serving with Elastic Memory Pool}},
  journal = {arXiv preprint arXiv:2406.17565},
  year = {2024},
  url = {https://arxiv.org/abs/2406.17565}
}

@article{tai,
  author = {Chao Wang and Pengfei Zuo and Zhangyu Chen and Yunkai Liang and Zhou Yu and Ming-Chang Yang},
  title = {{Prefill-Decode Aggregation or Disaggregation? Unifying Both for Goodput-Optimized LLM Serving}},
  journal = {arXiv preprint arXiv:2508.01989},
  year = {2025},
  url = {https://arxiv.org/abs/2508.01989}
}

@article{adr,
  author = {Yunkai Liang and Zhangyu Chen and Pengfei Zuo and Zhi Zhou and Xu Chen and Zhou Yu},
  title = {{Injecting Adrenaline into LLM Serving: Boosting Resource Utilization and Throughput via Attention Disaggregation}},
  journal = {arXiv preprint arXiv:2503.20552},
  year = {2025},
  url = {https://arxiv.org/abs/2503.20552}
}

@article{cd,
  author = {Qizhe Zhang and Mengzhen Liu and Lichen Li and Ming Lu and Yuan Zhang and Junwen Pan and Qi She and Shanghang Zhang},
  title = {{Beyond Attention or Similarity: Maximizing Conditional Diversity for Token Pruning in MLLMs}},
  journal = {arXiv preprint arXiv:2506.10967},
  year = {2025},
  url = {https://arxiv.org/abs/2506.10967}
}

@article{sparse,
  author = {Jiahui Wang and Zuyan Liu and Yongming Rao and Jiwen Lu},
  title = {{SparseMM: Head Sparsity Emerges from Visual Concept Responses in MLLMs}},
  journal = {arXiv preprint arXiv:2506.05344},
  year = {2025},
  url = {https://arxiv.org/abs/2506.05344}
}

@article{air,
  author = {Kai Huang and Hao Zou and Bochen Wang and Ye Xi and Zhen Xie and Hao Wang},
  title = {{AirCache: Activating Inter-modal Relevancy KV Cache Compression for Efficient Large Vision-Language Model Inference}},
  journal = {arXiv preprint arXiv:2503.23956},
  year = {2025},
  url = {https://arxiv.org/abs/2503.23956}
}

@inproceedings{liu2026tgv,
  author = {Jizhihui Liu and Ruizi Han and Miao Zhang and Rui Shao and Xuebo Liu and Weili Guan and Yaowei Wang},
  title = {{TGV-KV: Text-Grounded KV Eviction for Vision-Language Models}},
  booktitle = {Proceedings of the 43rd International Conference on Machine Learning},
  series = {Proceedings of Machine Learning Research},
  volume = {306},
  pages = {76409--76424},
  year = {2026},
  url = {https://proceedings.mlr.press/v306/liu26ar.html}
}

@misc{liu2024llavanext,
  author = {Haotian Liu and Chunyuan Li and Yuheng Li and Bo Li and Yuanhan Zhang and Sheng Shen and Yong Jae Lee},
  title = {{LLaVA-NeXT: Improved Reasoning, OCR, and World Knowledge}},
  year = {2024},
  howpublished = {LLaVA project release},
  url = {https://llava-vl.github.io/blog/2024-01-30-llava-next/}
}

@article{feng2026e2llm,
  title={{E$^2$LLM}: Structure-Guided Efficient Inference
         for {LLMs} in Distributed Edge-{IoT} Environments},
  author={Feng, Xingyu and Yang, Huanqi and
          Chen, Zhuangzhuang and Luo, Chengwen and
          Wang, Yuzhu and Zhou, Zhangbing and
          Xu, Weitao and Leung, Victor C. M.},
  journal={IEEE Transactions on Mobile Computing},
  volume={25},
  number={9},
  pages={14239--14253},
  year={2026},
  doi={10.1109/TMC.2026.3676689}
}

@article{huang2026edgesd,
  title={{EdgeSD}: Efficient Speculative Decoding
         With Vision-Decoding Disaggregation for
         {MLLM} Inference in Edge-Cloud Networks},
  author={Huang, Hualong and Zhan, Wenhan and
          Duan, Hancong and Peng, Kai and
          Min, Geyong and Zhao, Zijia and
          Zhao, Zitian and Ye, Yalan},
  journal={IEEE Transactions on Mobile Computing},
  volume={25},
  number={8},
  pages={11537--11553},
  year={2026},
  doi={10.1109/TMC.2026.3667591}
}

@article{hua2026channel,
  title={Channel-Aware Vision Token Compression for
         Partitioned Large Vision-Language Models
         in Mobile Computing},
  author={Hua, Wenhui and Chen, Dezhao and
          Zhou, Jianyang and Chen, Lingyu and
          Hong, Xuemin and Cheng, Xiang},
  journal={IEEE Transactions on Mobile Computing},
  year={2026},
  note={Early Access},
  doi={10.1109/TMC.2026.3742782}
}

@InProceedings{pmlr-v306-feng26j,
  title = 	 {{C}ritical{KV}: Optimizing {KV} Cache Eviction from an Output Perturbation Perspective},
  author =       {Feng, Yuan and Lv, Junlin and Guo, Haoyu and Cao, Yukun and Zhou, S Kevin and Xie, Xike},
  booktitle = 	 {Proceedings of the 43rd International Conference on Machine Learning},
  pages = 	 {30221--30246},
  year = 	 {2026},
  editor = 	 {Zhang, Tong and Dudik, Miroslav and Jaggi, Martin and Agarwal, Alekh and Li, Sharon and Schuurmans, Dale and Zhu, Jerry and Berkenkamp, Felix and Dong, Hanze and Bietti, Alberto},
  volume = 	 {306},
  series = 	 {Proceedings of Machine Learning Research},
  month = 	 {06--11 Jul},
  publisher =    {PMLR},
}

@inproceedings{qin2025mooncake,
  author    = {Ruoyu Qin and others},
  title     = {{Mooncake}: Trading More Storage
               for Less Computation --- A
               {KVCache}-centric Architecture
               for Serving {LLM} Chatbot},
  booktitle = {Proc. USENIX Conf. File and Storage
               Technologies (FAST)},
  year      = {2025}
}
\vfill
\end{document}